\documentclass[11pt,a4paper]{article}

\usepackage[a4paper,margin=2.5cm]{geometry}
\usepackage[T1]{fontenc}
\usepackage[utf8]{inputenc}
\usepackage{lmodern}
\usepackage{microtype}
\usepackage{setspace}
\usepackage{amsmath,amssymb,amsfonts,amsthm,mathrsfs}
\usepackage{bm}

\usepackage{graphicx}
\usepackage{booktabs}
\usepackage{multirow}
\usepackage{float}       
\usepackage[section]{placeins} 
\usepackage{caption}
\usepackage{subcaption}
\usepackage{algorithm}
\usepackage{algorithmicx}
\usepackage{algpseudocode}
\usepackage{listings}

\usepackage{xcolor}
\usepackage{textcomp}
\usepackage{enumitem}
\usepackage[numbers,sort&compress]{natbib}
\usepackage[hidelinks]{hyperref}
\usepackage[nameinlink,noabbrev]{cleveref}

\usepackage[title]{appendix}

\setkeys{Gin}{keepaspectratio}

\begin{document}

\title{Bayesian Optimization for Tea Brewing}
\author{Yuhao Zhang\\
\small Department of Physics, Technical University of Munich\\
\small James-Franck-Str. 1, 85748 Garching, Germany\\
\small \texttt{www.yuhao.zhang@gmail.com}}
\date{}

\maketitle

\begin{abstract}
Bayesian optimization (BO) is often encountered either through theoretical treatments or through applications in scientifically specialized domains. This work provides an accessible, end-to-end introduction to experimental BO through a more familiar problem of finding one evaluator's preferred black-tea recipe. A Gaussian-process surrogate and an exploration-modified lower confidence bound acquisition function guided a real sequence of tasting experiments. The design space was expanded progressively from steeping time, to steeping time and sugar, and finally to steeping time, sugar, and milk. The best measured recipe used a steeping time of 332~s, 13~g of sugar, and 44~ml of milk. By presenting the complete workflow within an experimentally familiar setting, this study provides a practical reference for experimentalists considering BO for their own applications. At its current state this work should be regarded as a single-evaluator tutorial and proof of concept rather than a generalized sensory study or a systematic comparison of optimization strategies.
\end{abstract}


\newpage
\section*{Purpose and scope}

Resources for learning Bayesian optimization (BO) broadly fall into two categories. Textbooks, interactive online tools, and methodological studies provide its theoretical and mathematical foundations, whereas published scientific applications demonstrate BO within specific experimental domains. Researchers seeking to conduct their own BO campaign must often combine these two bodies of knowledge to develop both an intuitive understanding of the method and the practical knowledge required for its implementation. Theoretical resources can be difficult to translate into concrete experimental decisions, while application studies frequently involve complex scientific systems whose objectives, constraints, and modelling choices require substantial domain-specific knowledge to fully appreciate. These factors leave a practical gap, especially for experimentalists who are interested in BO but do not yet have a clear starting point for applying it within their own work.

 This work therefore aims to bridge this gap by combining the theory necessary for practical BO deployment with an accessible, end-to-end experimental workflow demonstrated through a familiar system that can be understood without specialized domain knowledge. The workflow is intended primarily for experimental scientists who wish to understand not only the principal components of BO, but also the decisions and considerations involved in applying them. To present the workflow in an accessible and pedagogical manner, BO is demonstrated through the optimization of tea preparation. Tea provides a familiar experimental system in which the objective and preparation variables can be understood without specialized scientific knowledge, allowing attention to remain on the BO method itself. Through this case study, readers are guided through the principal stages of experimental BO, including formulating an experimental problem as an optimization task, defining the design space and objective, fitting and interpreting a Gaussian process surrogate, selecting an acquisition strategy to guide subsequent experiments and interpreting the final fitted model post-BO.

The tea experiment is treated as a genuine subjective optimization problem rather than as a purely illustrative numerical example. Recipes are physically prepared and evaluated, and the resulting data are analysed using the same scientific rigour as with any other domain-specific BO publication in more technically specialized applications. However, the study neither seeks a universally optimal tea recipe nor attempts to establish the general superiority of BO over classical experimental-design methods. Its purpose is to provide an accessible and reproducible case study through which the central concepts of experimental BO can be examined. The intention of this work is therefore not to provide a comprehensive theoretical treatment of BO, but to develop sufficient conceptual and practical understanding for readers to begin translating the workflow to their own experimental systems.

The three optimization tasks also provide a gradual visual introduction to BO in spaces of increasing dimensionality, progressing from a one-dimensional steeping-time curve to a two-dimensional steeping-time--sugar surface and finally to a three-dimensional steeping-time--sugar--milk landscape. This progression is a pedagogical choice rather than a required BO workflow.
\newpage

\section{Introduction}\label{sec1}
Although there is no universal consensus on the definition of tea, the Merriam-Webster dictionary defines it as "an aromatic beverage prepared from tea leaves by soaking them in boiling water".\cite{merriamwebster_tea} Following this loose definition, tea has a rich history spanning thousands of years and various cultures. The "tea plant" we commonly associate with tea today, \textit{Camellia sinensis}, is native to East Asia, likely originating in the borderlands of southwestern China and northern Myanmar. One of the earliest records of tea consumption dates back to China's Shang dynasty, where tea was used as a medicinal drink.\cite{Tea_history1heiss2007story} Since then people across different cultures have enjoyed tea in different forms and it can often be hard to find just the perfect brew for yourself.

For those not deeply invested in tea, simply enjoying different drinks without much thought can be satisfying. However, dedicated tea enthusiasts, much like coffee aficionados, pay close attention to the precise recipe needed to create their perfect brew. Finding the perfect recipe, however, is non-trivial and commonly involves a trial-and-error process guided by personal tastes. Instead of random trial-and-error processes, some may employ more advanced strategies such as design of experiment (DOE) methods\cite{DOE_montgomery2017}.

For complex recipes with multiple different ingredients, the conventional experience and intuition-based trial-and-error sampling methods are subject to bias and lack of exploration leading to risks of overlooking novel un-intuitive recipes. On the other hand, conventional DOE approaches sample the ingredient combinations in a predetermined fashion which prevents information from newly tested recipes from improving the sampling strategy. Additionally, these predetermined sampling strategies like grid search often oversample ingredient combinations where the taste remains relatively uniform, while inadequately sampling those combinations where slight changes in one ingredient can significantly impact the taste. In such cases it is  more important to focus on these sensitive ingredient combinations, as they are more likely to yield the tastiest recipes. These shortcomings not only prolong the process of finding the optimal tea recipe but also increase material use in the creation of subpar teas.

With the volume of tea consumption growing steadily from 2012 to 2026\cite{statista2022tea}, this study therefore aims to provide an efficient and more sustainable tea recipe sampling method allowing each new tea enjoyer to find their perfect blend while saving time and resources. To address the shortcomings of the aforementioned classical DOE or intuition-based sampling methods, we turn to Bayesian Optimization (BO)\cite{BO_book}. BO is a machine learning-assisted DOE approach that has become a popular tool in science \cite{BO_Glopt1,BO_Glopt2,BO_opt_advanced,Armi_Perovskite,Walsh_BO}. It is more sample efficient compared to traditional DOE methods and supports the incorporation of uncertainty in taste modelling. More detailed explanations of surrogate models and acquisition functions within the context of BO are given in Section~\ref{Background}.

In this study, 3 different tea recipes with increasing complexity are optimized to accommodate tea enjoyers who: add nothing into their tea, only add sugar, add sugar and milk. The first case is more relevant to eastern cultures like China where tea is enjoyed hot while the third case applies more to Western cultures like the United Kingdom where sugar and milk are commonly added.\cite{Tea_culBatten2024,Tea_cul2Wilmer2023} It is important to note that taste is subjective and therefore the results of this study are based solely on personal preference. Instead, this study provides a method one could use to efficiently find their own personal best brew.

\section{BO Background}\label{Background}
This section provides the background necessary to understand the general BO workflow and its key concepts within the context of this study. For more detailed discussions of BO and Gaussian processes, we refer readers to established texts \cite{BO_book,GP_book}. More intuitive and visual introductions are also available through online resources, such as those provided by Görtler et al. \cite{GP_visgörtler2019a} and Agnihotri and Batra \cite{GP_vis2agnihotri2020exploring}.

From this point onwards, to establish a more formal nomenclature, we define the process of finding the best-tasting recipe as optimization of the tea recipe. All possible variations of the recipes created from the different ingredient quantities will be also referred to as the design space. A sample point from this design space therefore corresponds to a unique tea recipe. For each recipe the measured tastiness score is the experimental objective, for which we wish to maximize as data-efficiently as possible.

BO involves two parts, a probabilistic surrogate model for predicting the desired target values from given input design variables, and an AF that proposes new input points for the target to be evaluated at. These new evaluated targets are then fed back into the surrogate model. The AF utilizes both the posterior mean and uncertainty of the surrogate model to balance exploration and exploitation. Exploitation refers to sampling points in the design space where the target is predicted to be a maximum or minimum, while exploration refers to sampling points where the predicted objective has high uncertainty in areas where data has not been sampled before. Consequently, BO is often more sample efficient compared to traditional DOE methods.

\subsection{Design space and target function}
The first step is to define the design variables and the target to be modelled. We define a single datapoint within this design space as vector $\boldsymbol{x}=(x_1,x_2,\ldots,x_D)^{T}$ of $D$ controllable input variables. Although inputs can also be categorical or discrete, here we treat them as continuous. Their allowed combinations and prescribed bounds define the design space $\mathcal{X}$. The optimization target is an underlying latent function $f(\boldsymbol{x})$ that BO seeks to model and optimize. For this tea study, $f(\boldsymbol{x})$ represents the evaluator's underlying taste response given conditions $\boldsymbol{x}$, so that optimizing the target corresponds to maximizing preference. Experiments observe a noisy target value:
\begin{equation}
\label{eqn:noisy_observation}
y=f\left(\boldsymbol{x}\right)+\varepsilon,
\end{equation}
with independent observation noise also known as the aleatoric uncertainty modelled as
\begin{equation}
\label{eqn:observation_noise}
\varepsilon\sim\mathcal{N}\left(0,\sigma_{obs}^2\right).
\end{equation}
Here, $f(\boldsymbol{x})$ is the latent target and $y$ is the experimentally observed value and $\sigma_{obs}^2$ is the underlying variance of the independent observations.

\subsection{Surrogate model}
Any probabilistic machine learning model can be used as the surrogate model. A probabilistic model is one which gives probabilistic predictions of the target value such that given each input the model predicts a distribution of target values from which the uncertainty can be quantified. Such surrogates achieve this either with a frequentist or Bayesian approach\cite{frequentistvsZhang2022}. Frequentist approaches to uncertainty estimation include resampling methods such as the jackknife and bootstrap, as well as Monte Carlo methods for propagating input uncertainty~\cite{efron1979bootstrap,jcgm2008montecarlo}. In resampled ensembles, uncertainty can be assessed from the spread of predictions or disagreement among classification votes~\cite{breiman1996bagging}. Conformal prediction uses calibration errors to construct prediction intervals with finite-sample marginal coverage under exchangeability~\cite{lei2018distribution}. Random Forests are a good example of commonly used frequentist probabilistic surrogate models. Instead of relying on the predictions of multiple models, the Bayesian approach has uncertainty baked in the model. In such models, predictions are acquired by inferring the posterior probability of the model. A prominent model example and the one utilised in this study is a Gaussian Process (GP).

The GP surrogate places a prior over the latent target function:
\begin{equation}
\label{GP_nodata}
f\left(\boldsymbol{x}\right)\sim\mathcal{GP}\left(\mu(\boldsymbol{x}),K(\boldsymbol{x},\boldsymbol{x}')\right),
\end{equation}
where $\mu(\boldsymbol{x})$ and $K(\boldsymbol{x},\boldsymbol{x}')$ are the scalar mean and covariance functions. A GP is a distribution over functions for which every finite collection of function values has a joint multivariate normal distribution. The mean and covariance functions allow prior knowledge about the target to be encoded in the model. Bold notation below denotes vectors or matrices evaluated at finite sets of inputs. The surrogate is typically initialized with a small dataset chosen at random or using a sampling design. After $t$ observations, this dataset is
\begin{equation}
\label{Data}
\begin{aligned}
\mathcal{D}_{1:t}&=(\boldsymbol{X}_{1:t},\boldsymbol{y}_{1:t}),\\
\boldsymbol{X}_{1:t}&=[\boldsymbol{x}_1,\boldsymbol{x}_2,\ldots,\boldsymbol{x}_t]^{T},\qquad
\boldsymbol{y}_{1:t}=[y_1,y_2,\ldots,y_t]^{T}.
\end{aligned}
\end{equation}
Each row of $\boldsymbol{X}_{1:t}$ is one recipe. The vector $\boldsymbol{y}_{1:t}$ contains the noisy observations defined in Equation~\ref{eqn:noisy_observation}, rather than direct observations of the latent function values.

A common covariance function is the squared-exponential radial basis function (RBF) kernel:
\begin{equation}
\label{rbf}
K_{\mathrm{RBF}}\left(\boldsymbol{x},\boldsymbol{x}'\right)
=\sigma^2\exp\left(-\frac{\left\|\boldsymbol{x}-\boldsymbol{x}'\right\|^2}{2l^2}\right),
\end{equation}
where $\sigma^2$ is the kernel variance, and $l$ is the lengthscale. The kernel variance controls the magnitude of latent fluctuations about the prior mean, it is distinct from the observation-noise variance $\sigma_n^2$ which is an additional term that models the aleatoric uncertainty of Equation \ref{eqn:observation_noise}. More specifically $\sigma_n^2$ models $\sigma_{obs}^2$ and can be fixed or treated as an additional hyperparameter. The lengthscale controls how rapidly the modelled response varies across the design space. Two points separated by one lengthscale have a kernel correlation of $\exp(-1/2)\approx0.61$. A larger lengthscale encodes more gradual variation, whereas a smaller lengthscale permits faster variation. Equation~\ref{rbf} uses a single length scale shared across all design variables. An automatic relevance determination (ARD) formulation assigns a separate length scale to each variable, allowing the response to vary at different rates along different dimensions. A GP is considered non-parametric because it is not restricted to a fixed, finite-dimensional set of model parameters for modeling. Its suitability for a small dataset nevertheless depends on the kernel, hyperparameters, and noise assumptions as it is not immune to overfitting.

For compactness, we now omit the dataset subscripts and write $n=t$ for the number of observations. At prediction inputs $\boldsymbol{X}_*$, let $\boldsymbol{f}_*=f(\boldsymbol{X}_*)$ denote the vector of latent values. The noisy training observations and these latent prediction values have the joint distribution\cite{GP_book}
\begin{equation}
\label{joint_gauss}
\begin{bmatrix}\boldsymbol{y}\\\boldsymbol{f}_*\end{bmatrix}
\sim\mathcal{N}\left(
\begin{bmatrix}\boldsymbol{\mu}\\\boldsymbol{\mu}_*\end{bmatrix},
\begin{bmatrix}
\boldsymbol{K}+\sigma_n^2 I & \boldsymbol{k}^{T}\\
\boldsymbol{k} & \boldsymbol{C}
\end{bmatrix}\right).
\end{equation}
Here $\boldsymbol{\mu}=\mu(\boldsymbol{X})$ and $\boldsymbol{\mu}_*=\mu(\boldsymbol{X}_*)$ are vectors of prior means. The matrices $\boldsymbol{K}=K(\boldsymbol{X},\boldsymbol{X})$, $\boldsymbol{k}=K(\boldsymbol{X}_*,\boldsymbol{X})$, and $\boldsymbol{C}=K(\boldsymbol{X}_*,\boldsymbol{X}_*)$ contain, respectively, covariances between training inputs, cross-covariances between prediction and training inputs, and latent prior covariances between prediction points. The notation $K(\boldsymbol{A},\boldsymbol{B})$ denotes the matrix obtained by evaluating the scalar kernel at every pair of rows of $\boldsymbol{A}$ and $\boldsymbol{B}$. Observation noise appears in the training block as $\sigma_n^2 I$ because $\boldsymbol{y}$ contains noisy measurements; $\boldsymbol{C}$ contains no such additional noise term.

Conditioning on the observed dataset gives the latent GP posterior:
\begin{equation}
\label{conditioning}
f(\boldsymbol{x})\mid\mathcal{D}
\sim\mathcal{GP}\left(\mu_{\mathcal{D}}(\boldsymbol{x}),K_{\mathcal{D}}(\boldsymbol{x},\boldsymbol{x}')\right).
\end{equation}
Assuming a zero prior mean, its mean and covariance functions are
\begin{equation}
\label{posterior_mean}
\mu_{\mathcal{D}}(\boldsymbol{x})
=K(\boldsymbol{x},\boldsymbol{X})\left(\boldsymbol{K}+\sigma_n^2 I\right)^{-1}\boldsymbol{y},
\end{equation}
and
\begin{equation}
\label{posterior_covariance}
K_{\mathcal{D}}(\boldsymbol{x},\boldsymbol{x}')
=K(\boldsymbol{x},\boldsymbol{x}')
-K(\boldsymbol{x},\boldsymbol{X})\left(\boldsymbol{K}+\sigma_n^2 I\right)^{-1}K(\boldsymbol{X},\boldsymbol{x}').
\end{equation}
At the finite prediction set $\boldsymbol{X}_*$, these expressions give the mean vector $\boldsymbol{\mu}_{\mathcal{D},*}=\boldsymbol{k}(\boldsymbol{K}+\sigma_n^2 I)^{-1}\boldsymbol{y}$ and latent covariance matrix $\boldsymbol{K}_{\mathcal{D},**}=\boldsymbol{C}-\boldsymbol{k}(\boldsymbol{K}+\sigma_n^2 I)^{-1}\boldsymbol{k}^{T}$. This posterior describes uncertainty in the latent target. Observation noise influences it through conditioning with $\boldsymbol{K}+\sigma_n^2 I$.

A future experimental observation also contains fresh measurement noise:
\begin{equation}
\label{eqn:future_observation}
y_*=f(\boldsymbol{x}_*)+\varepsilon_*,\qquad
\varepsilon_*\sim\mathcal{N}(0,\sigma_n^2).
\end{equation}
For independent future noise at the prediction points, the posterior predictive distribution is
\begin{equation}
\label{posterior_predictive}
\boldsymbol{y}_*\mid\mathcal{D}
\sim\mathcal{N}\left(\boldsymbol{\mu}_{\mathcal{D},*},\boldsymbol{K}_{\mathcal{D},**}+\sigma_n^2 I\right).
\end{equation}
Note that the latent posterior and the predictive distribution for future observations have the same mean but the latter includes the additional observation-noise variance $\sigma_n^2$. Regarding Equation \ref{eqn:future_observation} the latent posterior is used to model the underlying target $f(\boldsymbol{x}_*)$, whereas the noisy predictive distribution describes uncertainty in an actual future measurement and predicts $y_*$.

One common approach to fitting the hyperparameters is to maximize the marginal log likelihood. Under the same zero-mean assumption, this is
\begin{equation}
\label{marginalloglik}
\log p\left(\boldsymbol{y}\mid\boldsymbol{X}\right)
=-\frac{1}{2}\boldsymbol{y}^{T}\left(\boldsymbol{K}+\sigma_n^2 I\right)^{-1}\boldsymbol{y}
-\frac{1}{2}\log\left|\boldsymbol{K}+\sigma_n^2 I\right|
-\frac{n}{2}\log(2\pi).
\end{equation}
The dense covariance matrix factorization required to evaluate Equation~\ref{marginalloglik} and condition the GP scales as $\mathcal{O}(n^3)$ with the number of observations $n$. In practice, linear systems are solved using a factorization rather than explicitly forming the inverse. When hyperparameter priors are included, fitting instead maximizes the sum of the log likelihood and the log hyperparameter prior.

\subsection{Acquisition function}
The acquisition function guides experimental data collection. After fitting the GP to the current dataset, it uses the posterior to select a new input $\boldsymbol{x}$ at which to measure $y$. Exploration favours locations where the latent target is uncertain, whereas exploitation favours locations predicted to improve on the current best target value.

A standard confidence-bound formulation uses the posterior mean and uncertainty of the latent target $f(\boldsymbol{x})$, rather than the predictive uncertainty of a future noisy observation. In this formulation, $\sigma_n^2$ is not added to the latent posterior variance when evaluating the acquisition function. Measurement noise still affects acquisition through the conditioning term $\boldsymbol{K}+\sigma_n^2 I$. Thus, the exploration term reflects uncertainty about the underlying target, rather than directly rewarding irreducible measurement variability. Implementations can also use noisy predictive uncertainty, the distinction matters when specifying the acquisition settings.

\begin{figure}[H]
    \centering
    \includegraphics[width=0.8\linewidth]{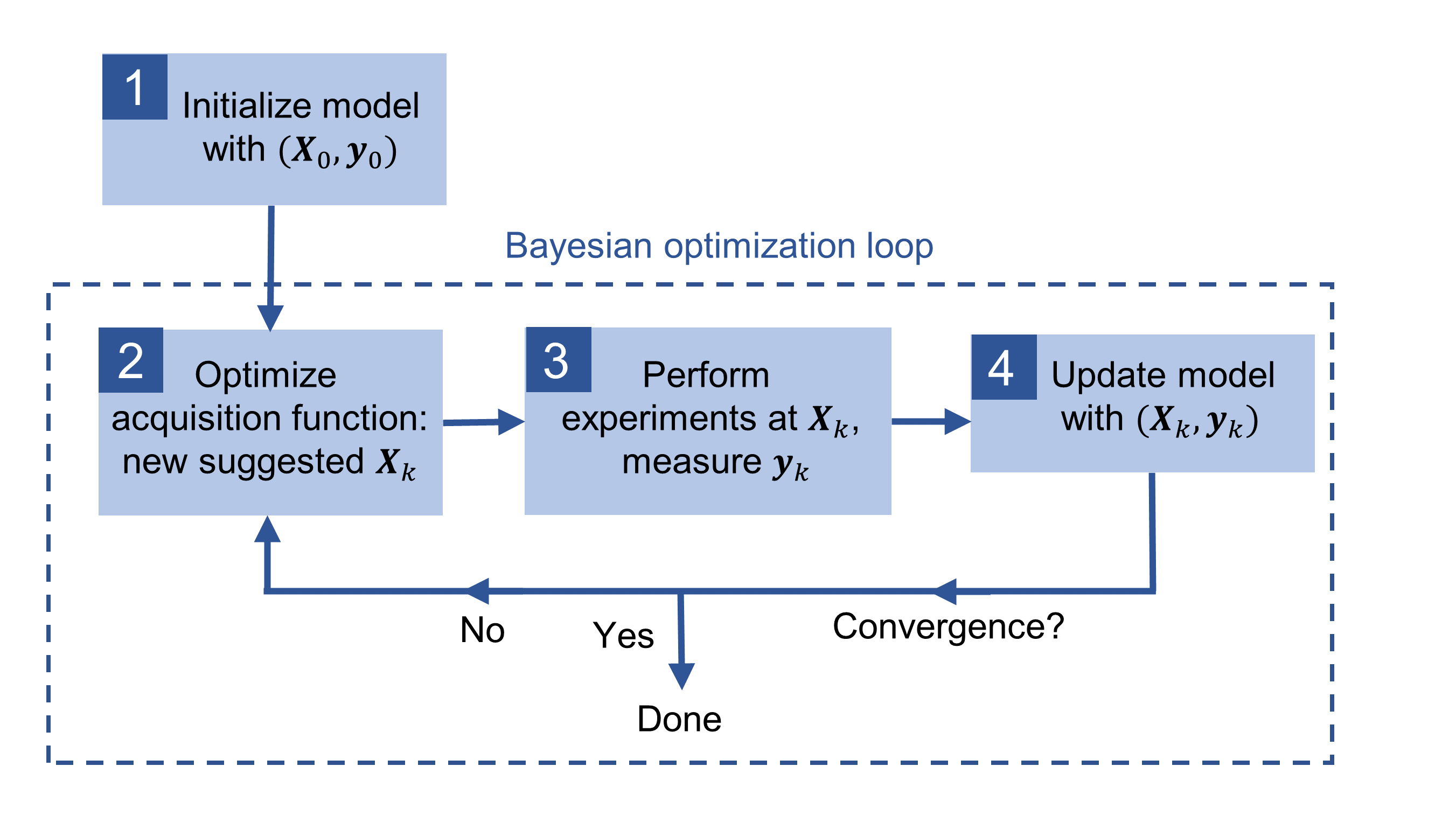}
    \caption{Flowchart illustrating the BO cycle.}
    \label{fig:BO_loop}
\end{figure}

For minimization, the latent-uncertainty form of the exploration-modified lower confidence bound (eLCB)\cite{todorovic2019boss}:

\begin{equation}
\label{eLCB}
\mathrm{eLCB}(\boldsymbol{x})
= \mu_{\mathcal{D}}(\boldsymbol{x}) - \kappa \sigma_{\mathcal{D}}(\boldsymbol{x}),
\qquad
\sigma_{\mathcal{D}}(\boldsymbol{x})
= \sqrt{K_{\mathcal{D}}(\boldsymbol{x},\boldsymbol{x})}.
\end{equation}
At a set of prediction points, the corresponding standard deviations are the elementwise square roots of the diagonal of $\boldsymbol{K}_{\mathcal{D},**}$. The exploration weight grows with the number of observations $n$ and the design-space dimension $D$:
\begin{equation}
\label{kappa}
\kappa=\sqrt{2\log_{10}\left(n^{(D/2)+2}\cdot\pi^2/0.3\right)}.
\end{equation}
The next sampling location is obtained by minimizing the acquisition function:
\begin{equation}
\label{minimize_eLCB}
\boldsymbol{x}_{t+1}
=\underset{\boldsymbol{x}\in\mathcal{X}}{\operatorname{argmin}}\;\mathrm{eLCB}(\boldsymbol{x}).
\end{equation}
The negative uncertainty term $-\kappa\sigma_{\mathcal{D}}(\boldsymbol{x})$ lowers the acquisition value in uncertain regions, making them more attractive under minimization and promoting exploration. The sign and optimization direction must be consistent: a lower confidence bound $\mu_{\mathcal{D}}-\kappa\sigma_{\mathcal{D}}$ is minimized, whereas an upper confidence bound $\mu_{\mathcal{D}}+\kappa\sigma_{\mathcal{D}}$ is maximized. A simplified overview of the BO process is visualised in Figure~\ref{fig:BO_loop}.

\section{Method}
In this section, the methodology for each of the three optimization tasks is defined. Black tea was used for all tasks since the pairing of black tea and milk is commonly recommended compared to other tea types.\cite{Milk_blackSimpleLooseLeaf2021,Milk_black2PlumDeluxe2023,Milk_black3GoldenMoonTea2023} The black tea used was Twinings English Breakfast Tea. For each experiment, one tea bag was brewed with 200 ml of freshly boiled water in a ceramic mug. The target was defined as a numerical tastiness score from 0 to 10 based on the personal preference of the author. Scores in the range 0--2 correspond to undrinkable samples, 2--4 to bad tasting samples, 4--6 to average samples, 6--8 to pleasant samples, and 8--10 to excellent samples.


Three design spaces of increasing dimensionality were considered. In the first case, which represents drinkers who do not add anything to their tea, only the steeping time was optimized. In the second case, steeping time and sugar mass were optimized. In the third case, steeping time, sugar mass, and milk volume were optimized. The corresponding design variable bounds were:
\begin{equation}
    60 \leq t \leq 420\ \mathrm{s},
\end{equation}
\begin{equation}
    0 \leq m_{\mathrm{sugar}} \leq 50\ \mathrm{g},
\end{equation}
and
\begin{equation}
    0 \leq V_{\mathrm{milk}} \leq 200\ \mathrm{ml}.
\end{equation}
Here $t$ is the steeping time, $m_{\mathrm{sugar}}$ is the mass of granulated sugar, and $V_{\mathrm{milk}}$ is the volume of semi-skimmed milk. These bounds were chosen to include both conventional and deliberately extreme recipes so that the model could learn the boundaries between acceptable and unacceptable tea. The maximum milk volume was set to 200 ml because above this value the drink would contain more milk than brewed tea and would no longer be primarily tea. In this work, milk is assumed to have the same density as water (1 g/mL), allowing its mass in grams and volume in millilitres to be used interchangeably for unit conversions.

The equipment and items used for all optimization cases were:
\begin{itemize}
    \item water kettle,
    \item ceramic mug,
    \item teaspoon,
    \item food-grade temperature probe,
    \item semi-skimmed milk,
    \item white granulated sugar,
    \item food scale.
\end{itemize}

\subsection{Bayesian Optimization Implementation}\label{3.1_method}
Bayesian optimization was implemented in Python using the BOSS package. The collection of different tea recipes forms the model input matrix $\boldsymbol{X}$, where each row represents a specific recipe within the design space. The corresponding measured taste scores are stored in the vector $\boldsymbol{y}_{\mathrm{taste}}$. BOSS was run as a minimization package, therefore, the model was trained on $\boldsymbol{y}=-\boldsymbol{y}_{\mathrm{taste}}$ so that maximizing taste was equivalent to minimizing the objective. BOSS subtracts the current training-target mean before fitting and restores it in reported predictions, the zero-mean equations therefore apply to these centred targets. Reported taste predictions reverse the objective sign, while posterior standard deviations are unchanged. For each BO step, a GP surrogate with a fixed observation-noise variance of $\sigma_n^2=0.01$ and a zero-mean prior on mean-centred targets was fitted using all available taste scores in the current design space. The GP kernel is composed of a scale kernel combined with a product of dimension-specific radial basis function (RBF) kernels. Each RBF kernel operates on a single input dimension, corresponding to individual design variables such as steeping time, sugar, and milk. Furthermore, each kernel is assigned its own gamma prior over the lengthscale hyperparameter. See section \ref{sec:si_bo_settings} (SI) for more details on the model kernel settings. The eLCB acquisition function defined in Equation \ref{eLCB} was used to propose the next recipe. Each recipe was physically prepared, tasted and scored with the result appended to the existing dataset before refitting the surrogate for the next BO iteration.

Initial exploratory points for the one-dimensional steeping-time case were generated using Sobol sampling. Four Sobol points were generated within the range 60--420 s. As the design space was expanded, previously measured lower-dimensional data were retained acting as the initial points by assigning zero values to the newly introduced ingredient variables. Thus, the no-sugar steeping-time measurements also served as zero-sugar data for the steeping-time--sugar optimization, and the no-milk measurements served as zero-milk data for the final steeping-time--sugar--milk optimization.

For the supplementary concentration model, the recorded sugar masses were converted before fitting to $c=100m_{\mathrm{sugar}}/(200+V_{\mathrm{milk}})$ in grams per 100~ml of nominal water plus milk. The same 55 taste observations were then fitted using inputs $(t,c,V_{\mathrm{milk}})$, the RBF product kernel, and fixed noise variance 0.01. The rectangular model bounds were 60 to 420~s, 0 to 25~g per 100~ml, and 0 to 200~ml milk. Predictions for visualization were evaluated only at transformed recipes satisfying the original sugar mass limit. The extended rendering includes milk values up to 300~ml as extrapolation. This retrospective representation check did not change the original BO campaign.

\subsection{Case 1 Method: Steeping Time}
Usual steeping times given for black tea range from 3--5 minutes,\cite{Steept1artfultea2024,Steep2whittard2024} after which the tea bag is removed. To accommodate both lighter and stronger brews, the explored steeping-time bounds were widened to 1--7 minutes. In this case the design vector was
\begin{equation}
    \boldsymbol{x} = [t],
\end{equation}
where $t$ was measured in seconds. The optimization bounds used in the BOSS model were therefore $\boldsymbol{x}\in[60,420]$.

The steps taken to prepare each tea sample for case 1 were:
\begin{enumerate}
    \item Place a single tea bag into a ceramic mug.
    \item Boil water in the kettle.
    \item Pour 200 ml of freshly boiled water into the mug containing the tea bag and start the steeping timer.
    \item Remove the tea bag once the required steeping time is reached.
    \item Measure the beverage temperature using the temperature probe.
    \item Allow the drink to cool to a drinkable temperature of $60\,^{\circ}\mathrm{C}$ before tasting and assigning a score.
\end{enumerate}
The condition-score data pairs were then recorded ready for the next BO iteration using BOSS.

\subsection{Case 2 Method: Steeping Time \& Sugar}
For the second optimization case, sugar was added as a second design variable. The design vector was
\begin{equation}
    \boldsymbol{x} = [t,m_{\mathrm{sugar}}],
\end{equation}
with bounds $60\leq t\leq420$ s and $0\leq m_{\mathrm{sugar}}\leq50$ g. A wide sugar range was deliberately used so that the model could observe both low-sugar and over-sweetened regions of the design space.

The tea preparation procedure followed case 1, with the addition that the required mass of granulated sugar was weighed and added into the ceramic mug before pouring the freshly boiled water (step 3). After removing the tea bag (step 4) the drink was stirred until all the sugar dissolved before temperature measurement and tasting. Measurements from case 1 were included in this dataset as observations with $m_{\mathrm{sugar}}=0$ g. These points acted as initial points for the steeping time and sugar BO process.

\subsection{Case 3 Method: Steeping Time, Sugar \& Milk}
The final optimization case added milk as a third design variable. The design vector was
\begin{equation}
    \boldsymbol{x} = [t,m_{\mathrm{sugar}},V_{\mathrm{milk}}],
\end{equation}
with bounds $60\leq t\leq420$ s, $0\leq m_{\mathrm{sugar}}\leq50$ g, and $0\leq V_{\mathrm{milk}}\leq200$ ml. The upper milk bound corresponds to a milk volume equal to the brewed tea water volume. Larger values were excluded because they would make milk the dominant component of the drink.

The preparation procedure followed case 2, with the addition that the required milk volume was added after removing the tea bag. Measurements from the previous cases were retained in the three-dimensional dataset with $V_{\mathrm{milk}}=0$ ml.

\section{Results}
\subsection{Stage 1: Optimized Steeping Time Recipe}\label{sec:results_1d}
\begin{figure}[H]
    \centering
    \includegraphics[width=0.8\linewidth]{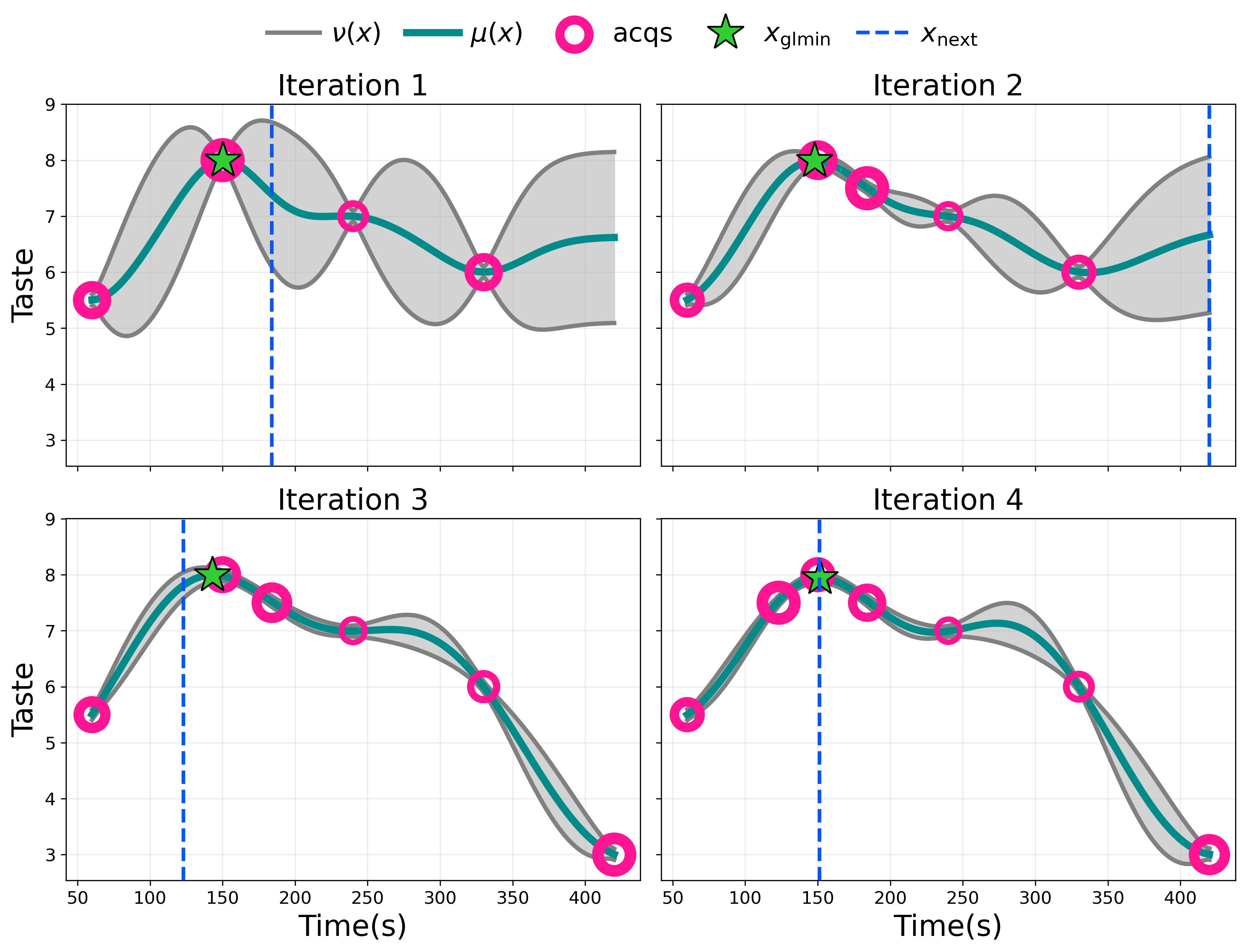}
    \caption{Evolution of the GP posterior for taste as a function of steeping time. Shading denotes one latent posterior standard deviation, excluding additional observation noise. Measured recipes are shown as pink circles, the next proposed location by a blue dashed line, and the GP-predicted optimum by a green star. Each panel fits all observations available at that stage.}
    \label{fig:steep}
\end{figure}

The steeping-time stage began with four Sobol points and added three BO-selected recipes, giving seven observations in total. Figure~\ref{fig:steep} presents the GP posterior mean and latent standard deviation before the first BO acquisition and after each acquired recipe was added.

The best measured score in this stage was 8/10 at 150~s. After all seven observations, the GP predicted an optimum at 151~s with a mean taste of 7.95. The fitted kernel variance was 3.07 and the steeping-time lengthscale was 61.0~s corresponding to approximately 17\% of the steeping time design width (360~s).

\subsection{Stage 2: Optimized Steeping Time + Sugar Recipe}\label{sec:results_2d}
\begin{figure}[H]
    \centering
    \includegraphics[width=0.8\linewidth]{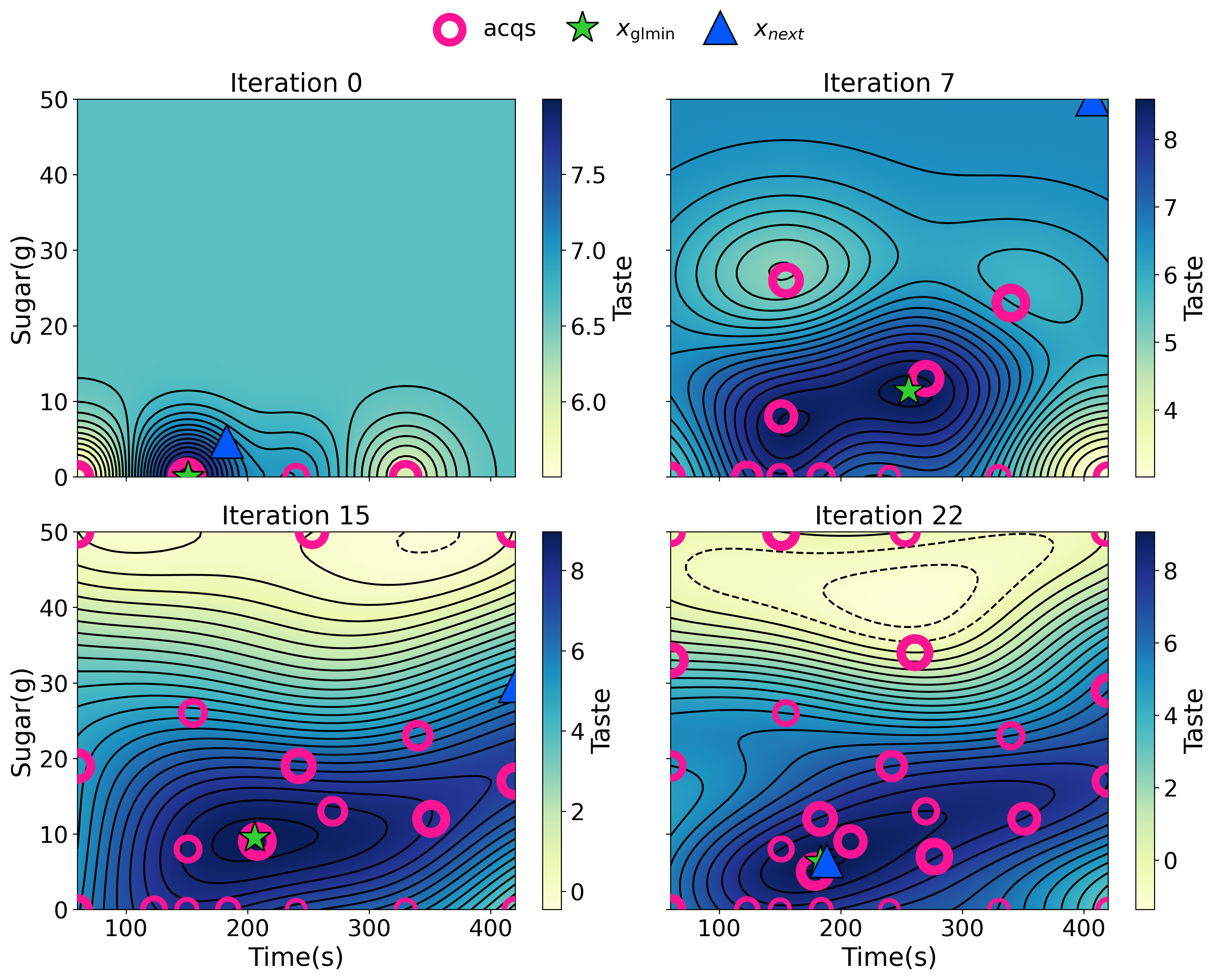}
    \caption{Evolution of the posterior mean taste across steeping time and sugar. Measured recipes are shown as pink circles, the next proposed recipe by a blue triangle, and the GP-predicted optimum by a green star. The inherited one-dimensional observations lie on the zero-sugar boundary.}
    \label{fig:steep&sugar}
\end{figure}

The two-dimensional stage retained the seven steeping-time observations at $m_{\mathrm{sugar}}=0$ and added 19 recipes, giving 26 observations. Figure~\ref{fig:steep&sugar} shows posterior-mean contours at four checkpoints in this process.

The final two-dimensional GP predicted an optimum at 186~s and 6.47~g sugar with a mean taste of 9.06. The best measured score was 9/10, obtained at both $(208~\mathrm{s},9~\mathrm{g})$ and $(179~\mathrm{s},5~\mathrm{g})$. All three measured recipes at 50~g sugar received 0/10.

The fitted steeping-time and sugar lengthscales were 112.7~s and 9.29~g, respectively, corresponding to 31\% and 19\% of their design-space bounds.

Latent posterior standard deviation maps at the same four checkpoints are provided in Figure~\ref{fig:SI_2d_uncertainty}.

\subsection{Stage 3: Optimized Steeping Time + Sugar + Milk Recipe}\label{sec:results_3d}
\begin{figure}[H]
    \centering
    \includegraphics[width=0.8\linewidth]{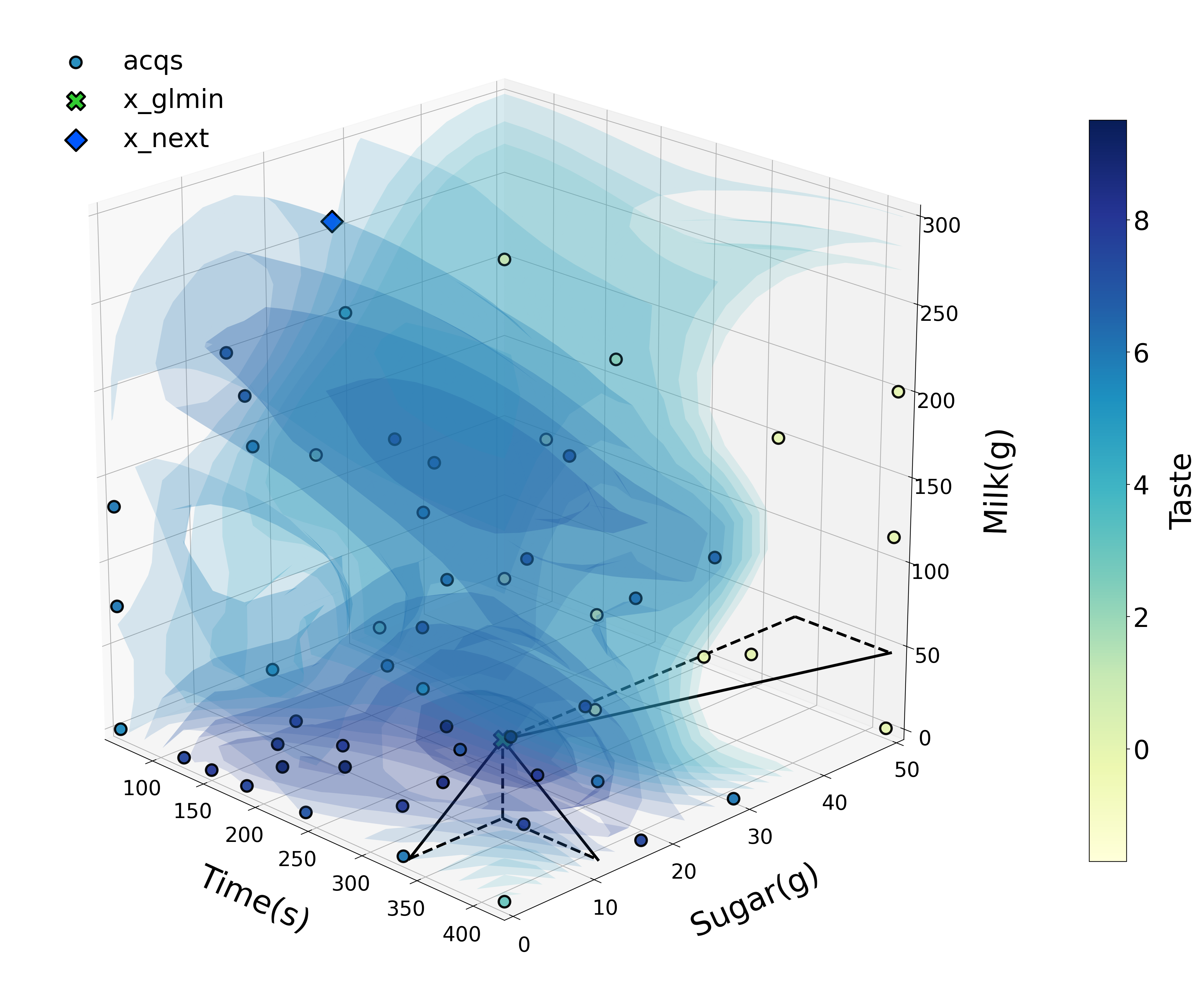}
    \caption{Final three-dimensional GP posterior mean shown as taste iso-surfaces over steeping time, sugar, and milk. The milk axis is extended to 300(g) in this rendering to show the model extrapolation beyond the experimental upper bound of 200(g), interpretation in the text is restricted to the experimental design space. Measured recipes use the same colour scale as the surface. The unevaluated, post-run proposal is marked by a blue square and the GP-predicted optimum by a green cross. Iso-surfaces visualize the fitted surrogate and should not be read as a directly measured taste landscape.}
    \label{fig:steep&sugar&milk}
\end{figure}

The final stage embedded all 26 earlier observations at $V_{\mathrm{milk}}=0$ and added 29 recipes with milk, giving 55 observations in the fitted dataset. Figure~\ref{fig:steep&sugar&milk} depicts the final GP posterior mean as taste iso-surfaces together with the measured recipes. The best observed recipe was 332~s steeping time, 13~g sugar, and 44~ml milk, with a score of 9.5/10. The final GP predicted an optimum at 334~s, 12.3~g sugar, and 45.7~ml milk with a mean taste of 9.52.

The final kernel variance was 9.26. The fitted lengthscales were 118.5~s for steeping time, 9.57~g for sugar, and 50.0~ml for milk, corresponding to 33\%, 19\%, and 25\% of their respective design-space bounds.

Figure~\ref{fig:SI_3d_concentration} presents the posterior mean from the supplementary concentration input fit, and Table~\ref{tab:SI_3d_hyperparameter_comparison} reports the fitted hyperparameters for both input representations. The concentration input fit gives kernel variance 9.168 and lengthscales 122.989~s, 4.260~g per 100~ml, and 37.517~ml.

\subsection{GP evaluation}\label{sec:gp_evaluation}
\begin{figure}[htbp]
    \centering
    \includegraphics[width=\linewidth]{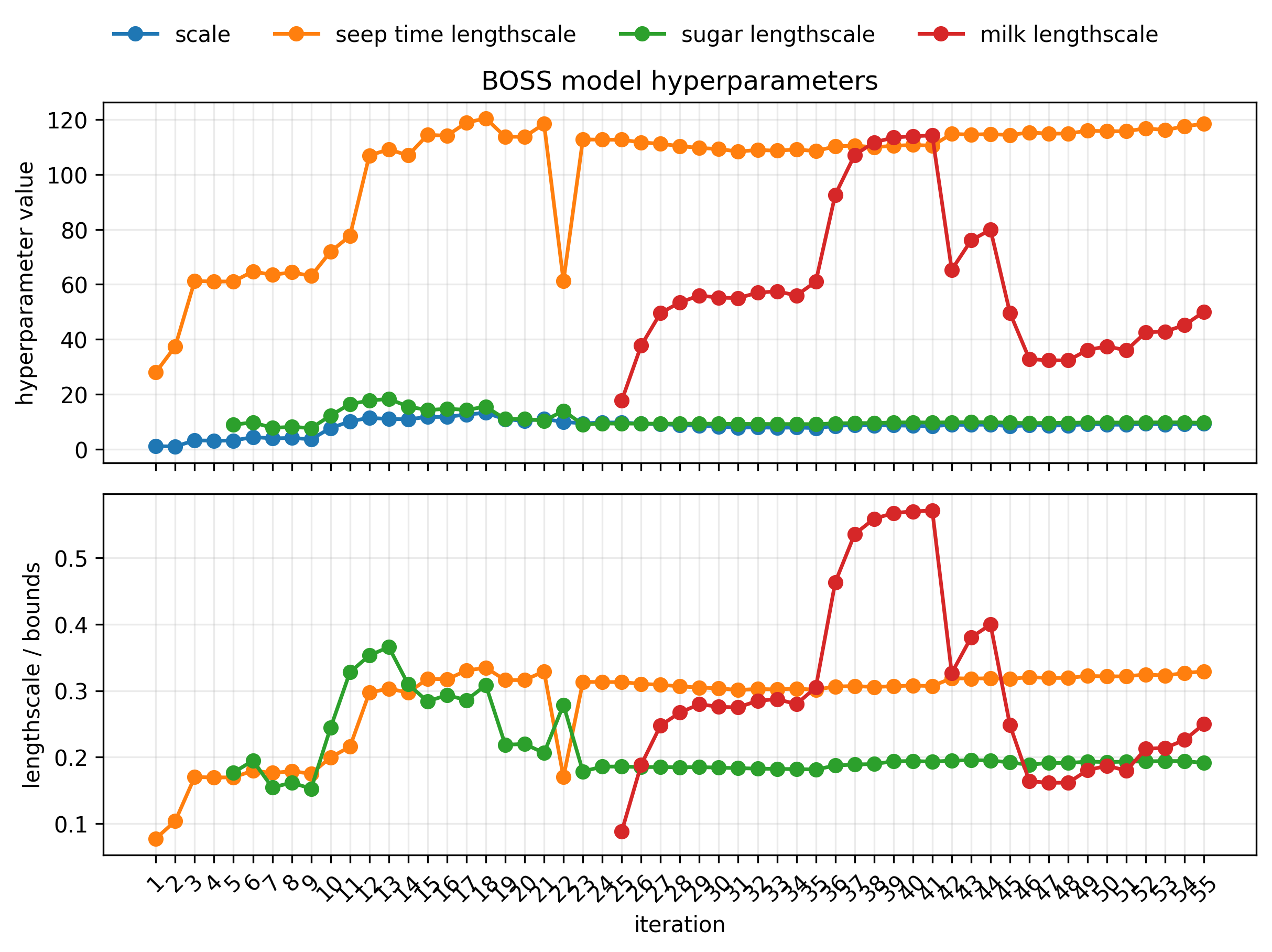}
    \caption{GP hyperparameter evolution over the complete progressive experiment. The upper panel shows the fitted kernel variance, labelled scale, and input lengthscales in their native units. The lower panel shows lengthscales divided by the width of the corresponding design variable. Changes in dimensionality occur when sugar and milk are introduced. Earlier observations are retained at zero values of each new variable.}
    \label{fig:hypers}
\end{figure}

Figure~\ref{fig:hypers} shows rapid changes while each stage is first being learned, followed by comparatively stable steeping time and sugar lengthscales. The milk lengthscale varies more strongly than the others. In the final fit, the lengthscales divided by their design widths are approximately 0.33 for steeping time, 0.19 for sugar, and 0.25 for milk.

Refitting growing prefixes of randomly reordered observations provides an additional view of hyperparameter evolution. Figure~\ref{fig:SI_shuffle_hypers} presents the lengthscales divided by their design widths for shuffle seeds 0 through 9. Every final fit uses the same complete dataset and recovers mutually consistent hyperparameters across the ten tested shuffles. These retrospective refits use existing ratings and do not constitute additional BO experiments.

\begin{figure}[htbp]
    \centering
    \includegraphics[width=\linewidth]{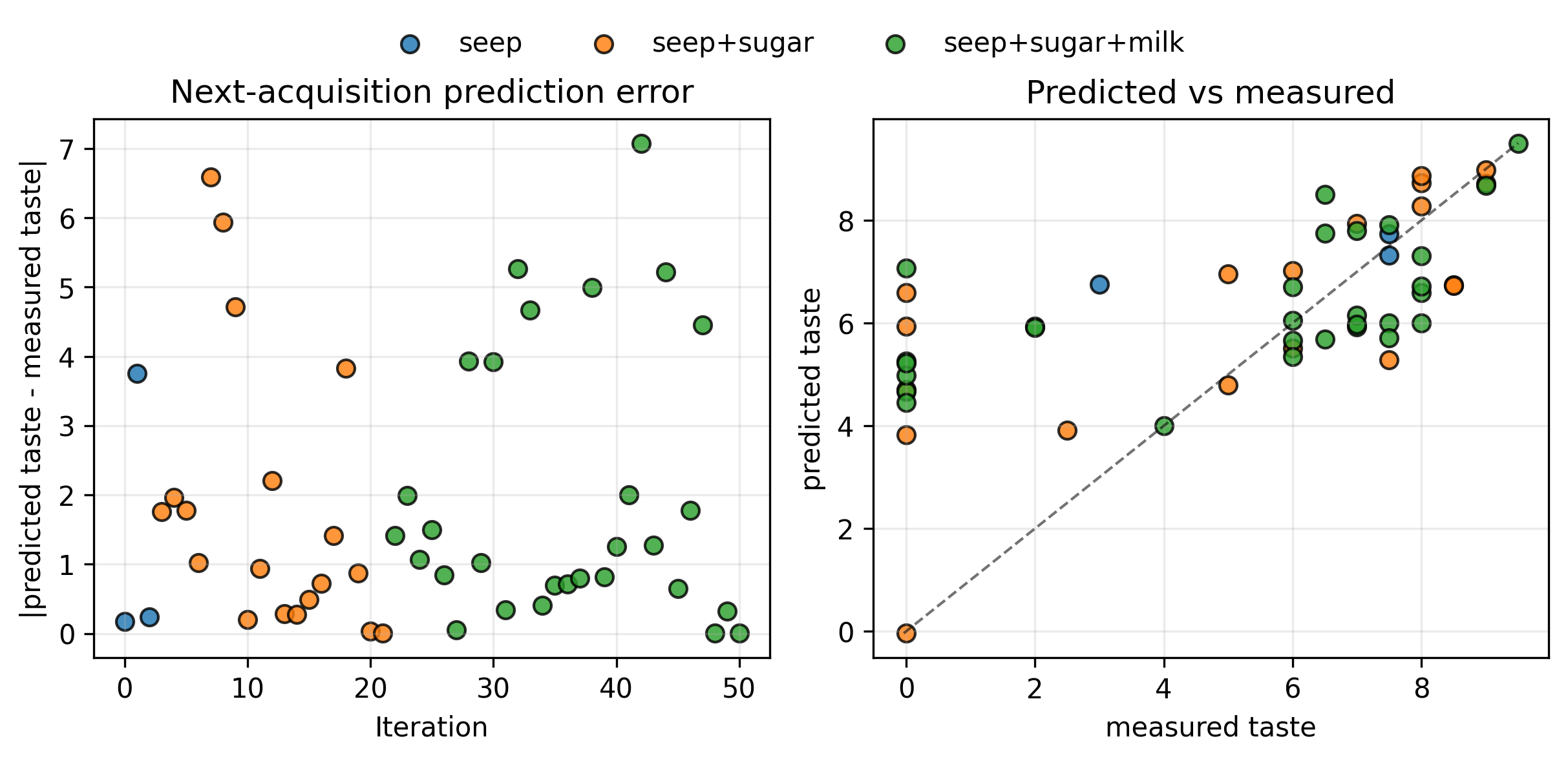}
    \caption{Prediction behaviour along the BO trajectory. The left panel shows the absolute difference between the GP mean prediction and the subsequently measured taste at each next acquired recipe. The right panel shows the parity plot for taste, with the dashed line denoting model predictions that perfectly agree with observations. These are prospective errors at adaptively selected acquisition points, rather than errors on an independent random test set.}
    \label{fig:prediction_error}
\end{figure}

Figure~\ref{fig:prediction_error} compares the prediction at each BO selected recipe with the score subsequently measured there, before that score was used for refitting. Large errors occur at some poorly supported boundaries and unexpectedly low scores, while small errors occur near the ends of the two and three dimensional sequences.

\section{Discussion}\label{sec:discussion}
\subsection{Analysis of Final Fitted Landscapes}
The one-dimensional stage in Section~\ref{sec:results_1d} shows the BO loop in its most interpretable form. The four initial observations already indicated that intermediate steeping times were preferred, and three subsequent acquisitions were sufficient for the predicted optimum to settle near 151~s (Figure~\ref{fig:steep}). The posterior mean is approximately arch-shaped over the investigated range: very short steeping produces a weaker tea, whereas the lowest observed score occurred at the longest tested time of 420~s. A preference for neither an under-steeped nor an over-steeped cup is a plausible interpretation of this pattern, although the GP establishes only the evaluator-specific statistical relationship. The marked contraction of posterior uncertainty around the sampled optimum indicates local convergence under the fitted model. It does not imply that all experimental uncertainty has disappeared, particularly because the observation noise was fixed at a small value.

Adding sugar changes both the dimensionality of the problem and the location of the inferred optimum. As reported in Section~\ref{sec:results_2d}, the predicted steeping time moves from 151 to 186~s while the optimum enters the new dimension at 6.47~g sugar. More generally, the favourable ridge in the final panel of Figure~\ref{fig:steep&sugar} tilts toward larger sugar amounts at longer steeping times. For this evaluator's taste preferences, the trend reveals a balance between sweetness and tea strength. A stronger brew can accommodate more sugar, whereas the same sugar amount may dominate a more weakly steeped cup. The uncertainty maps in Figure~\ref{fig:SI_2d_uncertainty} also show why convergence is less visually complete than in one dimension. Confidence increases around the acquired recipes, but appreciable uncertainty remains in sparsely sampled parts of the larger design space.

The addition of milk shifts the predicted optimum further, to 334~s, 12.3~g sugar, and 45.7~ml milk (Section~\ref{sec:results_3d} and Figure~\ref{fig:steep&sugar&milk}). A plausible physical interpretation is that alongside the modified flavour profile, milk dilutes both sweetness and tea strength, allowing additional sugar while favouring a longer steeping time. The best measured recipes are broadly consistent with this account. The 9/10 two-dimensional recipe at 208~s and 9~g sugar contains 4.5~g added sugar per 100~ml of brewed water, whereas the 9.5/10 final recipe at 332~s, 13~g sugar, and 44~ml milk contains approximately 5.3~g added sugar per 100~ml of nominal final liquid. For context, the latter concentration is approximately half the 10.6~g sugar per 100~ml listed for a full-sugar cola\cite{CocaCola_sugar2026}.
The arch-shaped response in Figure~\ref{fig:steep} shows a nonlinear dependence of preference on steeping time. The tilted ridge in Figure~\ref{fig:steep&sugar} suggests an interaction between steeping time and sugar amount, as the preferred sugar amount increases with steeping time. These patterns, which are to be expected in recipe optimization tasks, motivate a surrogate that can represent both nonlinear responses and interactions within the low data regime. A flexible neural network can capture these relationships, but with so few ratings, its predictions between tested recipes may be poorly constrained. A quadratic response surface can be fitted with relatively few observations, but its second-order form cannot capture more complex higher-order interactions. Standard regression trees can capture nonlinear interactions, but their piecewise-constant predictions represent gradual changes in taste preference as abrupt steps between groups of recipes. They also lack an explicit distinction between variability in taste ratings and modelling uncertainty. A Gaussian process with a smooth kernel and an explicit observation noise model is well suited to this setting. It interpolates smoothly between evaluated recipes and is not bound to conform to some polynomial form and quantifies uncertainty in terms of both variability in taste ratings and modelling uncertainty.

Figure~\ref{fig:SI_3d_concentration} shows a GP fitted using sugar concentration instead of sugar mass, $100m_{\mathrm{sugar}}/(200g+M_{\mathrm{milk}}(g))$ where $M_{\mathrm{milk}}$ is the mass of the milk. The overall landscape and physical location of the predicted optimum remain largely similar in these fits. The input coordinates are related by an invertible nonlinear transformation. The landscape appears compressed along the concentration axis because the original 0--50~g sugar interval maps to at most 0--25~g per 100~ml and contracts further as milk volume increases. This visual compression is therefore expected and should not be interpreted as evidence that the fitted model has become more sensitive to sugar. Retaining sugar and milk as separate raw variables asks the GP to learn their relationship from observations while allowing milk to affect preference through more than dilution alone. Neither representation is universally preferable: concentration can incorporate useful domain knowledge, whereas raw controllable variables avoid concealing separate ingredient effects when the assumed transformation is incomplete.

\subsection{BO Evaluation}
Because seconds, grams, and millilitres span different numerical ranges, the normalized lengthscales reported in Section~\ref{sec:gp_evaluation} and the lower panel of Figure~\ref{fig:hypers} are more informative for comparisons between inputs. When a new optimization variable (sugar, milk) is introduced, its initial lengthscale value is weakly identified because all inherited observations share its zero reference value. It becomes empirically informative only after acquisitions spread along that direction. The stronger variation of the milk lengthscale reflects the limited and evolving coverage of the third dimension. The final normalized lengthscales indicate that the surrogate represents preference as changing most rapidly with sugar relative to its investigated range, most gradually with steeping time, and intermediately with milk.

Figure~\ref{fig:SI_shuffle_hypers} shows the dependence of the fitted lengthscales on observation order while keeping the final dataset fixed. Across all shuffles, the same hyperparameter ordering was recovered, with comparable hyperparameter values at the final iterations. These hyperparameters therefore support the interpretation that the fitted representation has stabilized given the data. However, these hyperparameters should not be assigned direct physical meaning, as their inferred values are influenced by the available data, model bounds, kernel choice, and prior assumptions. Instead, they are model dependent proxies for how the fitted response varies across the input ranges.

The prediction errors presented in Section~\ref{sec:gp_evaluation} and Figure~\ref{fig:prediction_error} provide a complementary view of learning. Large errors are not necessarily BO failures, as an exploratory experiment is valuable precisely when it reveals that the current surrogate is wrong. Conversely, small errors when acquisitions return to well supported regions are consistent with accurate local predictions. For example, the model fitted to the first 54 observations predicted a taste of approximately 9.5 for the final recipe at 332~s, 13~g sugar, and 44~ml milk before its measured score of 9.5 was added. Overall, the model appears to be more optimistic than pessimistic in its taste predictions at the sampled acquisition points. This is evident from the parity plot in Figure~\ref{fig:prediction_error}, where more points lie above the line of equality than below it, with many observations receiving taste scores of zero despite the model predicting higher values. Such behaviour is not unexpected given the excessively broad bounds chosen for the sugar variable (relative to the evaluator's preferences), with most recipes containing more than 30~g of sugar scoring close to 0/10. These large discrepancies can therefore be largely attributed to the exploratory nature of BO when sampling recipes with sugar contents exceeding 30~g or 60\% of the upper bound. Indeed, all observations with measured taste scores of zero and higher predicted values correspond to recipes containing sugar (the two and three dimensional stages). More appropriately chosen bounds, particularly a lower upper bound for the sugar variable, could have excluded a substantial portion of the design space associated with poor taste, potentially reducing the number of BO iterations required to converge to the optimum. However, even with some prior knowledge, such insights often only emerge retrospectively upon completion of the BO campaign.

Because these recipes were selected adaptively, the sequence is a diagnostic of model behaviour along the BO trajectory rather than an independent test set estimate of generalization error. The figure reports point predictions rather than interval coverage and therefore does not assess uncertainty calibration.

\subsection{Limitations}
Taste is inherently subjective and does not constitute a deterministic characterization method, as scores may vary with factors such as evaluator state, tasting order, preparation variability, prior expectations. In addition, no replicate evaluations were performed, so the variability of individual scores could not be quantified and anomalous observations could not be distinguished. Finally, all scores were obtained from a single evaluator, meaning that the inferred response surface represents a personalized preference landscape and should not be interpreted as generalizable to other individuals. While broad trends in the preference landscape may be shared across evaluators, the location and shape of the optimum are expected to remain individual-specific. To obtain a more general population-level taste landscape, evaluations would need to be collected from a sufficiently large and diverse pool of evaluators spanning a broad range of taste preferences. The ensemble of these individual landscapes could then be used to characterize the average structure of the population preference landscape, while also preserving the variability in preferences and optimal recipes between individuals. Ultimately the predicted optimum and apparent ingredient relationships should consequently be treated as recommendations from the fitted GP rather than as a known global optimum or the true human taste landscape.

\section{Conclusion}\label{sec13}
This study used a familiar tea-preparation problem to expose the full experimental BO loop. Four initial steeping-time measurements and three BO acquisitions produced a one-dimensional model with a predicted optimum at 151~s. Retaining those observations while adding sugar produced a two-dimensional optimum at 186~s and 6.47~g sugar. Retaining both earlier stages while adding milk produced a final predicted optimum at 334~s, 12.3~g sugar, and 45.7~ml milk. The best measured recipe, at 332~s, 13~g sugar, and 44~ml milk, scored 9.5/10 and anchored the final recommendation.

The principal outcome is not a universal tea recipe but a transparent account of how BO behaves in a real, noisy experiment. The posterior figures show how observations reshape the inferred landscape and reduce local uncertainty, the hyperparameter history shows how the surrogate's characteristic scales evolve, and the prospective prediction errors show both accurate local predictions and informative surprises. Progressive expansion preserves valid lower-dimensional observations as reference slices, but those points do not characterize the newly added directions and must be complemented by exploration. Within its single-evaluator scope, the campaign therefore demonstrates feasibility, interpretability, and data retention without claiming population-level preference or superior efficiency over direct three-dimensional BO or another optimization strategy.

\section*{Data and code availability}
The observation data, analysis notebooks, and figure generation code are available in the project repository at \url{https://gitlab.com/yuhzuu/bo_tea}.

\clearpage
\bibliographystyle{unsrtnat}
\bibliography{sn-bibliography}

@book{Tea_history1heiss2007story,
  author    = {Mary Lou Heiss and Robert J. Heiss},
  title     = {The Story of Tea: A Cultural History and Drinking Guide},
  year      = {2007},
  isbn      = {978-1-60774-172-5},
  publisher = {Ten Speed Press}
}

@misc{merriamwebster_tea,
  author       = {Merriam-Webster},
  title        = {Tea},
  year        = {2024},
  URL = {https://www.merriam-webster.com/dictionary/tea},
  urldate         = {2024-06-19}
}

@book{DOE_montgomery2017,
  title={Design and Analysis of Experiments},
  author={Montgomery, D.C.},
  isbn={9781119113478},
  lccn={2017002997},
  url={https://books.google.fi/books?id=Py7bDgAAQBAJ},
  year={2017},
  publisher={John Wiley \& Sons, Incorporated}
}

@book{BO_book,
  author    = {Garnett, Roman},
  title     = {{Bayesian Optimization}},
  year      = {2023},
  publisher = {Cambridge University Press}
}

@article{BO_Glopt1,
  title = {Local Bayesian optimizer for atomic structures},
  author = {Garijo del R\'{\i}o, Estefan\'{\i}a and Mortensen, Jens J\o{}rgen and Jacobsen, Karsten Wedel},
  journal = {Phys. Rev. B},
  volume = {100},
  issue = {10},
  pages = {104103},
  numpages = {9},
  year = {2019},
  month = {Sep},
  publisher = {American Physical Society},
  doi = {10.1103/PhysRevB.100.104103},
  url = {https://link.aps.org/doi/10.1103/PhysRevB.100.104103}
}

@article{BO_Glopt2,
  title = {Efficient Global Structure Optimization with a Machine-Learned Surrogate Model},
  author = {Bisbo, Malthe K. and Hammer, Bj\o{}rk},
  journal = {Phys. Rev. Lett.},
  volume = {124},
  issue = {8},
  pages = {086102},
  numpages = {6},
  year = {2020},
  month = {Feb},
  publisher = {American Physical Society},
  doi = {10.1103/PhysRevLett.124.086102},
  url = {https://link.aps.org/doi/10.1103/PhysRevLett.124.086102}
}

@article{BO_opt_advanced,
author = {Lampe, Carola and Kouroudis, Ioannis and Harth, Milan and Martin, Stefan and Gagliardi, Alessio and Urban, Alexander S.},
title = {Rapid Data-Efficient Optimization of Perovskite Nanocrystal Syntheses through Machine Learning Algorithm Fusion},
journal = {Advanced Materials},
volume = {35},
number = {16},
pages = {2208772},
doi = {https://doi.org/10.1002/adma.202208772},
url = {https://onlinelibrary.wiley.com/doi/abs/10.1002/adma.202208772},
eprint = {https://onlinelibrary.wiley.com/doi/pdf/10.1002/adma.202208772},
year = {2023}
}

@book{GP_book,
  author = {Rasmussen, Carl Edward and Williams, Christopher K. I.},
  ee = {https://www.worldcat.org/oclc/61285753},
  isbn = {026218253X},
  pages = {I-XVIII, 1-248},
  publisher = {MIT Press},
  series = {Adaptive computation and machine learning},
  title = {Gaussian processes for machine learning.},
  year = 2006
}

@article{GP_visgörtler2019a,
  author = {Görtler, Jochen and Kehlbeck, Rebecca and Deussen, Oliver},
  title = {A Visual Exploration of Gaussian Processes},
  journal = {Distill},
  year = {2019},
  note = {https://distill.pub/2019/visual-exploration-gaussian-processes},
  doi = {10.23915/distill.00017}
}

@article{GP_vis2agnihotri2020exploring,
  author = {Agnihotri, Apoorv and Batra, Nipun},
  title = {Exploring Bayesian Optimization},
  journal = {Distill},
  year = {2020},
  note = {https://distill.pub/2020/bayesian-optimization},
  doi = {10.23915/distill.00026}
}

@misc{statista2022tea,
  author       = {{Statista}},
  title        = {Volume of tea consumption worldwide from 2012 to 2025 (in billion kilograms) [Graph]},
  year         = {2022},
  howpublished = {In Statista},
  url          = {https://www.statista.com/statistics/940102/global-tea-consumption/},
  note         = {Retrieved June 20, 2024},
}

@Article{frequentistvsZhang2022,
author={Zhang, Hengrui
and Chen, Wei (Wayne)
and Iyer, Akshay
and Apley, Daniel W.
and Chen, Wei},
title={Uncertainty-aware mixed-variable machine learning for materials design},
journal={Scientific Reports},
year={2022},
month={Nov},
day={17},
volume={12},
number={1},
pages={19760},
issn={2045-2322},
doi={10.1038/s41598-022-23431-2},
url={https://doi.org/10.1038/s41598-022-23431-2}
}

@misc{Tea_culBatten2024,
  author = {Cecily Batten},
  title = {How Tea is Enjoyed Around the World},
  year = {2024},
  url = {https://www.selecta.com/ie/en/stories/how-tea-is-enjoyed-around-the-world},
  note = {Accessed: 2024-06-20}
}

@misc{Tea_cul2Wilmer2023,
  author = {Iris Nadine Wilmer},
  title = {How Tea is Enjoyed Around the World},
  year = {2023},
  url = {https://www.farleaves.com/blogs/news/how-tea-is-enjoyed-around-the-world},
  note = {Accessed: 2024-06-20}
}

@misc{Milk_blackSimpleLooseLeaf2021,
  author = {Simple Loose Leaf Tea Company},
  title = {Best Milk and Tea Pairings: Combinations for Best Flavor},
  year = {2021},
  url = {https://simplelooseleaf.com/blog/brewing-tea/milk-tea-pairings/},
  note = {Accessed: 2024-06-20}
}

@misc{Milk_black2PlumDeluxe2023,
  author = {Plum Deluxe},
  title = {Teas that Go Well with Milk},
  year = {2023},
  url = {https://www.plumdeluxe.com/blogs/blog/teas-that-go-well-with-milk},
  note = {Accessed: 2024-06-20}
}

@misc{Milk_black3GoldenMoonTea2023,
  author = {Golden Moon Tea},
  title = {The Rules for Adding Milk to Tea},
  year = {2023},
  url = {https://www.goldenmoontea.com/blogs/tea/106690631-the-rules-for-adding-milk-to-tea},
  note = {Accessed: 2024-06-20}
}

@misc{Steept1artfultea2024,
    author = {{ArtfulTea}},
    title = {How Long to Steep Tea: A Complete Guide},
    year = {2024},
    url = {https://artfultea.com/blogs/101/loose-leaf-tea-steep-time#:~:text=A%20typical%20black%20tea%20steep,dark%2C%20full%2Dbodied%20cup},
    note = {Accessed: 2024-06-22}
}

@misc{Steep2whittard2024,
    author = {{Whittard of Chelsea}},
    title = {Brew the Perfect Cup of Tea},
    year = {2024},
    url = {https://www.whittard.com/discover/tea-tips/brew-the-perfect-cup.html},
    note = {Accessed: 2024-06-22}
}

@article{Armi_Perovskite,
title = {A data fusion approach to optimize compositional stability of halide perovskites},
journal = {Matter},
volume = {4},
number = {4},
pages = {1305-1322},
year = {2021},
issn = {2590-2385},
doi = {https://doi.org/10.1016/j.matt.2021.01.008},
url = {https://www.sciencedirect.com/science/article/pii/S2590238521000084},
author = {Shijing Sun and Armi Tiihonen and Felipe Oviedo and Zhe Liu and Janak Thapa and Yicheng Zhao and Noor Titan P. Hartono and Anuj Goyal and Thomas Heumueller and Clio Batali and Alex Encinas and Jason J. Yoo and Ruipeng Li and Zekun Ren and I. Marius Peters and Christoph J. Brabec and Moungi G. Bawendi and Vladan Stevanovic and John Fisher and Tonio Buonassisi}
}

@Article{Walsh_BO,
  author    = {Yifan Wu and Aron Walsh and Alex M. Ganose},
  title     = {Race to the bottom: Bayesian optimisation for chemical problems},
  journal   = {Digital Discovery},
  year      = {2024},
  volume    = {3},
  number    = {6}, 
  pages     = {1086--1100},
  publisher = {RSC},
  doi       = {10.1039/D3DD00234A},
  url       = {http://dx.doi.org/10.1039/D3DD00234A}
}

@article{Cook_gamma,
author = {Cook, John},
year = {2010},
month = {01},
pages = {},
title = {Determining distribution parameters from quantiles},
journal = {UT MD Anderson Cancer Center Department of Biostatistics Working Paper Series}
}

@misc{CocaCola_sugar2026,
author = {{The Coca-Cola Company}},
title = {Coca-Cola Original Taste: Nutrition Information},
year = {2026},
url = {https://www.coca-cola.com/gb/en/brands/coca-cola-original-taste},
note = {Accessed: 2026-08-28}
}

@article{efron1979bootstrap,
  author  = {Efron, Bradley},
  title   = {Bootstrap Methods: Another Look at the Jackknife},
  journal = {The Annals of Statistics},
  year    = {1979},
  volume  = {7},
  number  = {1},
  pages   = {1--26},
  doi     = {10.1214/aos/1176344552}
}

@techreport{jcgm2008montecarlo,
  author      = {{Joint Committee for Guides in Metrology}},
  title       = {Evaluation of Measurement Data --- Supplement 1 to the
                 ``Guide to the Expression of Uncertainty in Measurement''
                 --- Propagation of Distributions Using a {Monte Carlo} Method},
  institution = {Joint Committee for Guides in Metrology},
  number      = {JCGM 101:2008},
  year        = {2008},
  doi         = {10.59161/JCGM101-2008}
}

@article{breiman1996bagging,
  author  = {Breiman, Leo},
  title   = {Bagging Predictors},
  journal = {Machine Learning},
  year    = {1996},
  volume  = {24},
  number  = {2},
  pages   = {123--140},
  doi     = {10.1007/BF00058655}
}

@article{lei2018distribution,
  author  = {Lei, Jing and G'Sell, Max and Rinaldo, Alessandro and
             Tibshirani, Ryan J. and Wasserman, Larry},
  title   = {Distribution-Free Predictive Inference for Regression},
  journal = {Journal of the American Statistical Association},
  year    = {2018},
  volume  = {113},
  number  = {523},
  pages   = {1094--1111},
  doi     = {10.1080/01621459.2017.1307116}
}

@article{todorovic2019boss,
  author  = {Todorovi{\'c}, Milica and Gutmann, Michael U. and
             Corander, Jukka and Rinke, Patrick},
  title   = {Bayesian inference of atomistic structure in functional materials},
  journal = {npj Computational Materials},
  year    = {2019},
  volume  = {5},
  pages   = {35},
  doi     = {10.1038/s41524-019-0175-2}
}

\clearpage
\setcounter{section}{0}
\setcounter{subsection}{0}
\setcounter{equation}{0}
\setcounter{figure}{0}
\setcounter{table}{0}
\renewcommand{\thesection}{S\arabic{section}}
\renewcommand{\thefigure}{S\arabic{figure}}
\renewcommand{\thetable}{S\arabic{table}}
\renewcommand{\theequation}{S\arabic{equation}}
\renewcommand{\theHsection}{supplement.\arabic{section}}
\renewcommand{\theHsubsection}{\theHsection.\arabic{subsection}}
\renewcommand{\theHequation}{supplement.\arabic{equation}}
\renewcommand{\theHfigure}{supplement.\arabic{figure}}
\renewcommand{\theHtable}{supplement.\arabic{table}}
\pdfbookmark[0]{Supplementary Information}{supplementary-information}
\begin{center}
{\LARGE Supplementary Information\par}
\vspace{0.5em}
{\large Bayesian Optimization for Tea Brewing\par}
\vspace{1em}
Yuhao Zhang\\
www.yuhao.zhang@gmail.com
\end{center}

\section{Bayesian Optimization Settings}\label{sec:si_bo_settings}

\begin{table}[H]
\centering
\begin{tabular}{p{0.25\textwidth} p{0.65\textwidth}}
\toprule
Base kernel & RBF \\
\midrule
Formulation & $K(\boldsymbol{x},\boldsymbol{x}')=\sigma^2\prod_{j=1}^{D}\exp\left[-\frac{(x_j-x_j')^2}{2l_j^2}\right]$ \\
\midrule
Scale prior & $\mathrm{Gam}\left(2,\left(\frac{1}{2\left(\max(\boldsymbol{y}) - \min(\boldsymbol{y})\right)}\right)^{2}\right)$ \\
\midrule
Lengthscale prior & $\mathrm{Gam}(\alpha, \lambda)$ \\
\midrule
Comments & -- \\
\bottomrule
\end{tabular}
\caption{RBF kernel with product formulation and Gamma priors}
\label{tab:boss_on_gam}
\end{table}

The vector $\boldsymbol{y}$ contains the negative measured taste scores, consistently with the main text. Here $\sigma^2$ is the overall kernel variance and $l_j$ is the lengthscale for input $j$. The covariance is a product of one-dimensional RBF factors, each acting on one input variable. This is the dimension-specific extension of the shared-lengthscale RBF in the main text. The shape and rate parameters, $\alpha$ and $\lambda$, are determined by specifying lower and upper quantiles using the method proposed by Cook et al.~\cite{Cook_gamma}, with $p_1 = 0.05$ and $p_2 = 0.5$ set relative to the input bounds for the given kernel.

\section{Additional Results}\label{sec:si_additional_results}

\subsection{Two-dimensional posterior uncertainty}

\begin{figure}[H]
    \centering
    \includegraphics[width=1\linewidth]{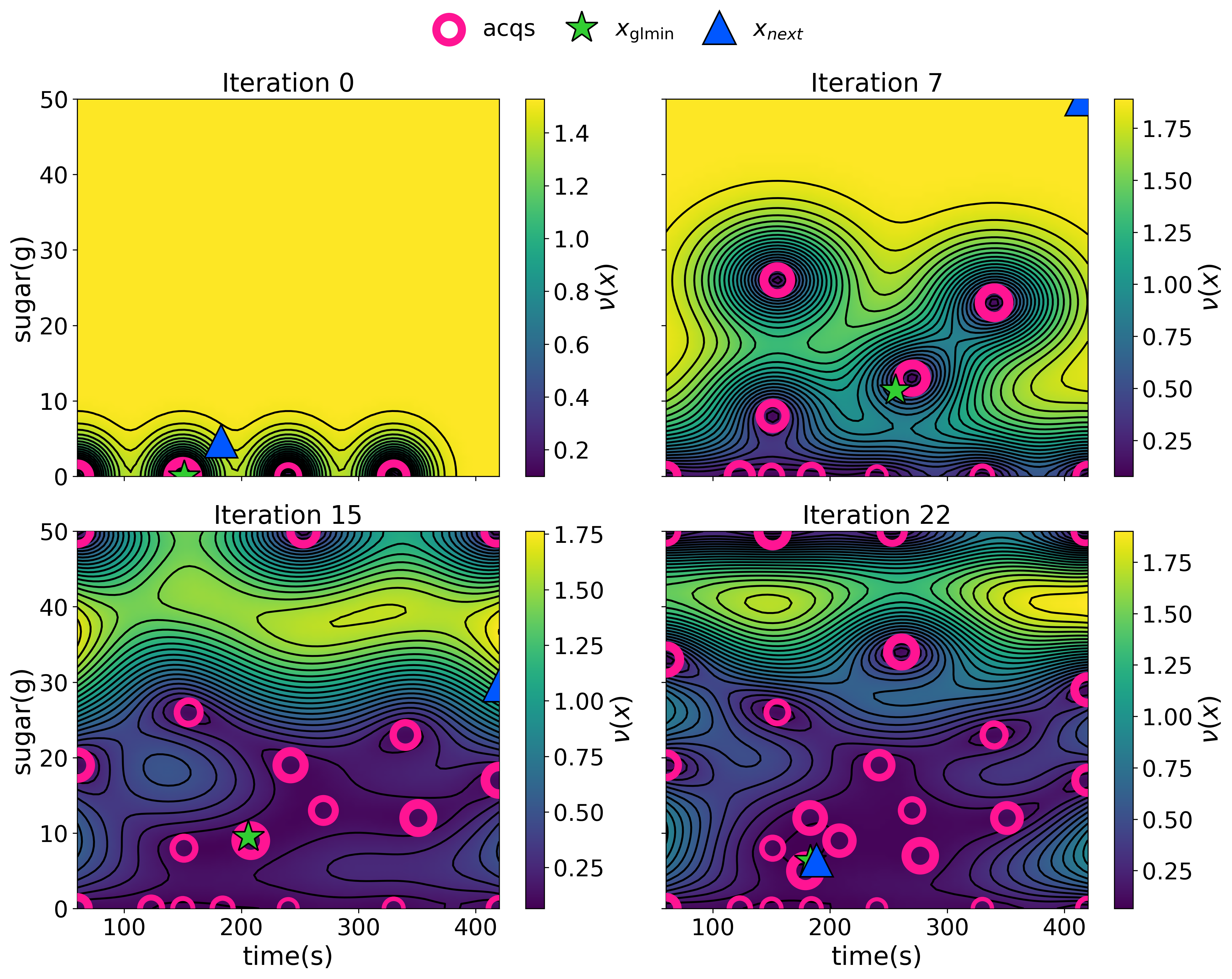}
    \caption{Evolution of the latent posterior standard deviation (excluding additional observation noise) for the steeping-time--sugar model at the same checkpoints as the posterior-mean contours in the main text. Measured recipes are shown as pink circles, the next proposed recipe by a blue triangle, and the GP-predicted optimum by a green star. Low uncertainty near observations and higher uncertainty in less-covered regions illustrate how strongly the latent response is constrained by the data.}
    \label{fig:SI_2d_uncertainty}
\end{figure}

\subsection{GP fitted using sugar concentration}

\begin{figure}[H]
    \centering
    \includegraphics[width=1\linewidth]{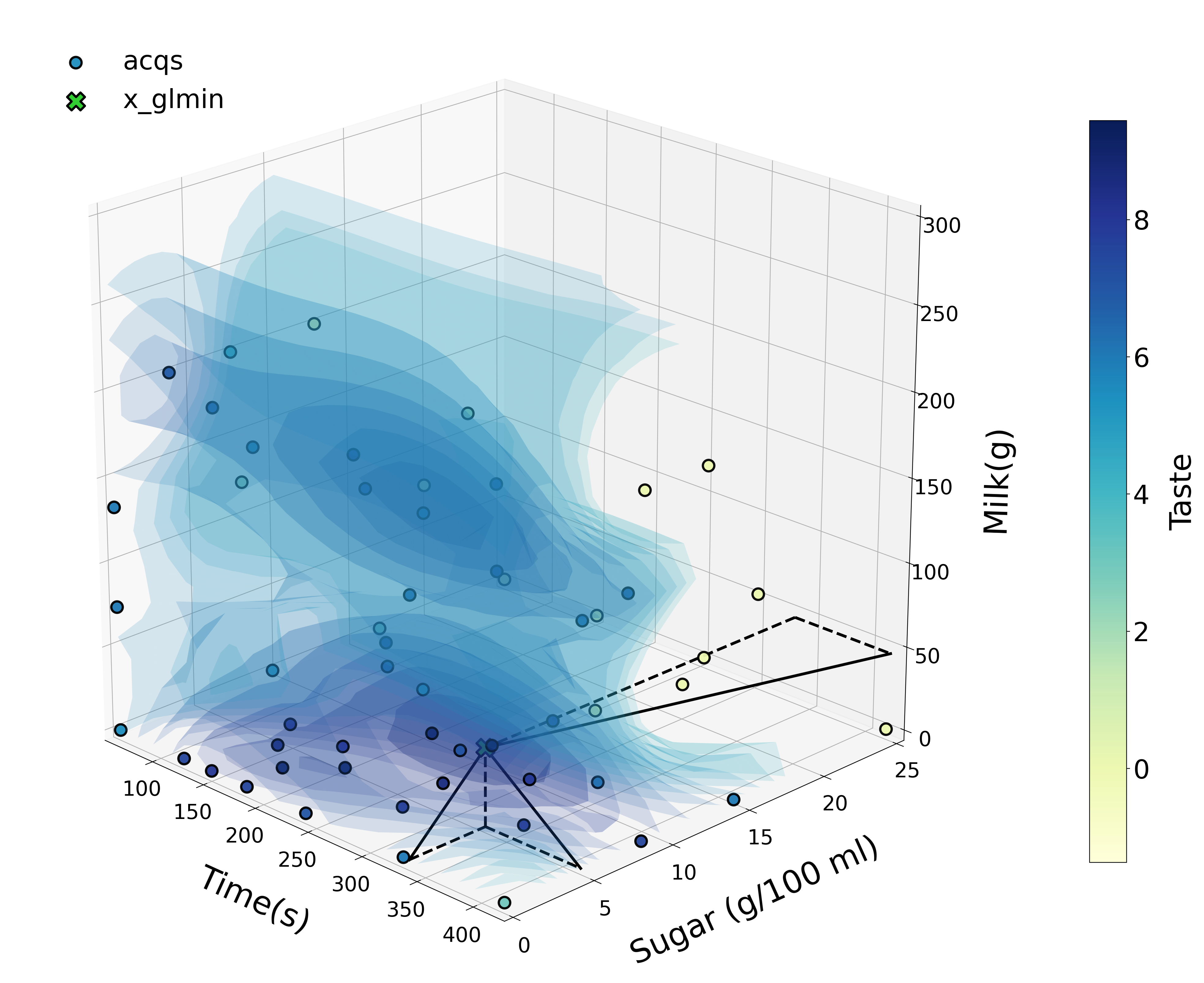}
    \caption{GP posterior mean fitted after converting the observed sugar masses to added sugar concentration, $100m_{\mathrm{sugar}}/(200+V_{\mathrm{milk}})$ g per 100~ml of nominal liquid. The model uses the same taste observations as the mass model, but is fitted independently in concentration coordinates. Surfaces are evaluated at transformed recipes within the original sugar mass limit. The green cross marks the best predicted grid recipe within the experimental bounds. An unevaluated post run proposal is displayed only if it satisfies those bounds. The milk axis extends to 300~ml, with values above 200~ml representing extrapolation. The colour scale shows predicted taste.}
    \label{fig:SI_3d_concentration}
\end{figure}

\begin{table}[H]
\centering
\resizebox{\textwidth}{!}{%
\begin{tabular}{lrrrr}
\toprule
 & \multicolumn{2}{c}{Raw-sugar model} & \multicolumn{2}{c}{Sugar-concentration model} \\
\cmidrule(lr){2-3}\cmidrule(lr){4-5}
Hyperparameter & Fitted value & Normalized & Fitted value & Normalized \\
\midrule
Kernel variance & 9.257 & -- & 9.168 & -- \\
Steeping-time lengthscale & 118.455 & 0.329 & 122.989 & 0.342 \\
Sugar-coordinate lengthscale & 9.568 & 0.191 & 4.260 & 0.170 \\
Milk lengthscale & 50.003 & 0.250 & 37.517 & 0.188 \\
\bottomrule
\end{tabular}
}
\caption{Final fitted hyperparameters for the three-dimensional GP using either sugar mass or added-sugar concentration as the second input. Both models use the same 55 taste observations, RBF product kernel, fixed noise variance of 0.01, and fitting procedure. Normalized lengthscales are divided by the corresponding rectangular input widths: 360~s, 50~g, and 200~ml for the raw-sugar model, and 360~s, 25~g per 100~ml, and 200~ml for the concentration model. Because the concentration transformation couples sugar and milk, the fitted lengthscales are representation-dependent and are not direct measures of causal ingredient importance.}
\label{tab:SI_3d_hyperparameter_comparison}
\end{table}

\subsection{Hyperparameter evolution under shuffled observation order}

\begin{figure}[H]
    \centering
    \includegraphics[width=\linewidth]{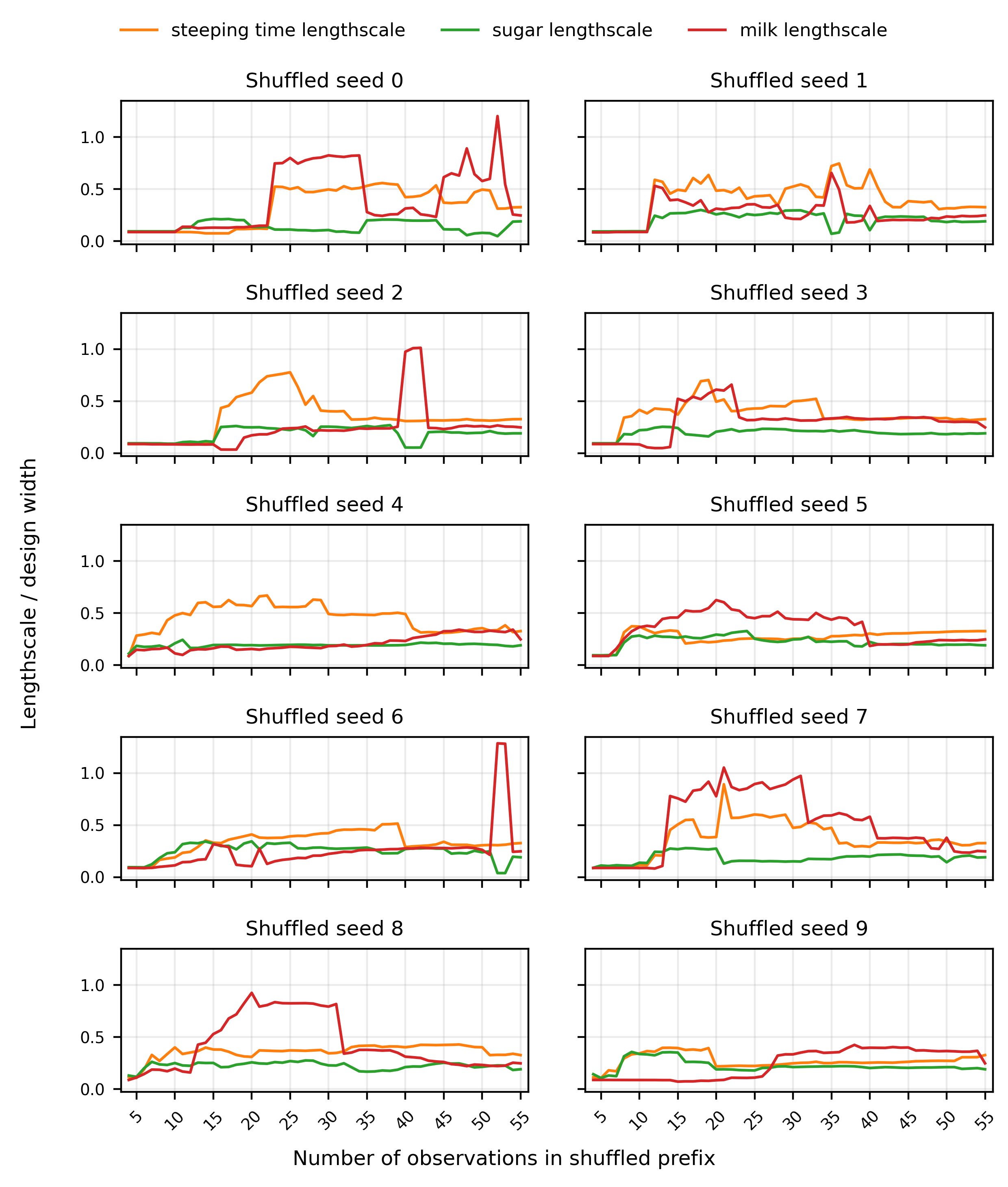}
    \caption{Fitted lengthscales divided by design widths for growing shuffled prefixes of the three input dataset. Seeds 0 through 9 increase across rows.}
    \label{fig:SI_shuffle_hypers}
\end{figure}

\end{document}